# Transfer Learning Framework for Data-Efficient Optimization of Synaptic Transistor Operation

**Benius Dunn[1], Lily Spencer[1], Mark Lee[2] and Julia W. P. Hsu[1,*]**

[1] Department of Materials Science and Engineering, The University of Texas at Dallas, Richardson, Texas 75080, USA
[2] Department of Physics, The University of Texas at Dallas, Richardson, Texas 75080, USA

*Author to whom any correspondence should be addressed.

**E-mail:** jwhsu@utdallas.edu

## Abstract

Using neuromorphic devices with short-term memory response to process signals requires optimal operating parameters to match the internal physical transient dynamics. In this work, we apply a transfer learning optimization framework to maximize the separability of history-dependent output states in a synaptic thin-film transistor for neuromorphic computing. We test this framework on both synthetic functions and real-world experiments to establish best practices for obtaining optimal device operating parameters with lower experimental cost than traditional methods. We then validate our results by applying the optimal parameters to classification tasks. The demonstrated framework holds promise for a wider range of engineering problems in which the optimization cost scales with output complexity.

## 1. Introduction

As increasing demands for computational speed and data processing volume are hindered by the Von Neumann bottleneck [1], neuromorphic computing architectures are emerging to bridge the gap through in-memory computing and in-sensor processing [2]. Neuromorphic systems that utilize devices with short-term synaptic plasticity (STP) are promising for processing time-series data in edge artificial intelligence and deep learning. By leveraging time-dependent electrical “fading memory” responses, synaptic devices can preprocess video and other multidimensional data to extract only the desired information and serve as input to a feed-forward neural network with reduced dimensions for data-efficient classification tasks, also known as physical reservoir computing (PRC) [3–10]. To implement these devices successfully, their operating parameters must be chosen to optimize the STP response, enabling accurate extraction of input information from a single output reading.

Optimizing STP responses is a high-dimensional problem of matching signal inputs to the device's internal physical transient dynamics and cannot be effectively solved using traditional grid search or one-variable-at-a-time approaches. To this end, the machine-learning-based approach of Bayesian optimization (BO) is a promising solution. BO efficiently optimizes multi-dimensional problems by training a surrogate model to learn the input-output relationship and an acquisition function to recommend incremental conditions to test, balancing exploration of uncertain regions with exploitation of known promising areas. This framework has proven successful in optimizing experimental design in materials science, chemistry, and engineering [11–19].

Conventional BO optimizes a single outcome and uses a single surrogate model. However, more advanced implementations allow simultaneous optimization of competing objectives (Multi-Objective BO) or integrate multiple surrogate models for correlated objectives (Multi-Task BO). With Multi-Task BO, one can leverage prior knowledge as a source task to optimize a new, but similar, problem (target task) [20,21]. Another application is to harness a cheap-to-evaluate problem as the source task to model and optimize a more expensive-to-evaluate true target task, provided the two tasks are sufficiently correlated [20–23]. This framework is a type of transfer learning, as illustrated in Figure 1 by a simplified one-dimensional example. Figure 1(a) shows the source and target functions graphically, which have a Pearson correlation coefficient of 0.67. For this example, it is assumed that the source function can be easily evaluated for many data points, while the target function is harder to evaluate, resulting in fewer data points. Figure 1(b) shows a Gaussian process (GP) regression model built from only three target function evaluations without using the source function. We call this a Single-Task GP. The Single-Task GP is clearly a poor surrogate (red solid line) for the ground-truth target function (red dotted line) because the regression model has no knowledge of what happens between data points. Figure 1(c) shows a GP regression target model (red dotted line) built from the same three target evaluations but now including information from the ten source evaluations shown in Fig. 1(a). We call this a Multi-Task GP. Because the Multi-Task GP draws on correlations between source and target, it “knows” roughly how the target should behave between data points, giving a significantly more accurate surrogate model of the expensive-to-evaluate target.

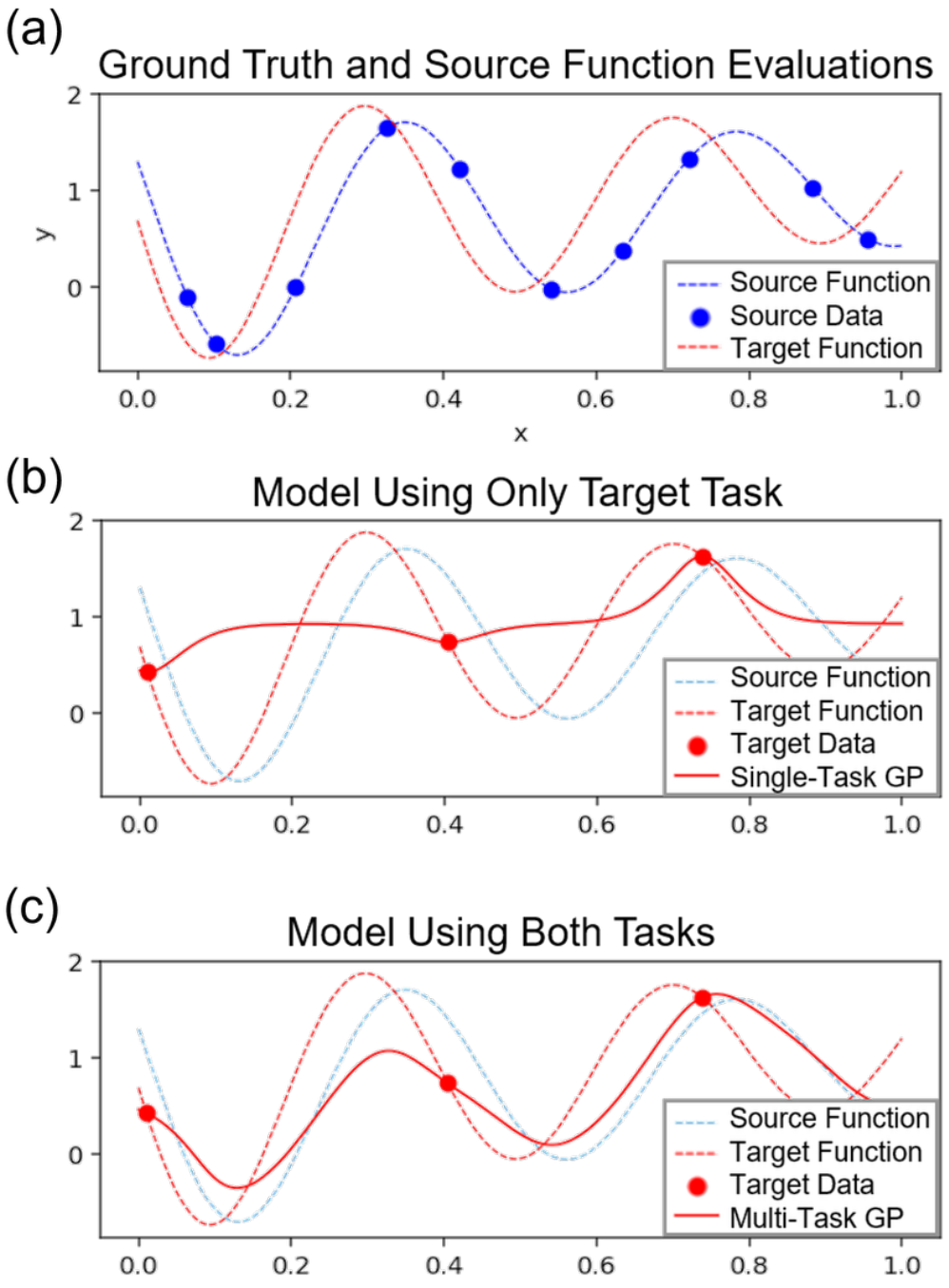

**Figure 1.** Example depiction of transfer learning for a 1-dimensional problem. (a) Ground truth “cheap to evaluate” source function with 10 evaluations, alongside ground truth “expensive to evaluate” target function. (b) Single-task GP posterior mean surrogate model from only 3 evaluations of target function. (c) Multi-Task GP posterior mean surrogate model from the same 3 evaluations of target function plus transferred 10 evaluations of source function.

In this paper, we introduce and evaluate a transfer learning approach to optimize operating parameters for $In_2O_3/Al_2O_3$ synaptic thin-film transistors (TFTs). We use a cheaper-to-evaluate source problem in the form of 4-bit binary pulse encoding and then transfer knowledge to a more expensive-to-evaluate target problem with 6-bit encoding, reaching an optimal separation of output states at a lower experimental cost than directly optimizing the target problem from scratch. We compare strategies for mapping the source problem and initializing knowledge transfer to the target problem in terms of their efficiency in converging to the optimum. We also extend this framework by leveraging knowledge acquired from one TFT device to quickly optimize a different device, starting directly from the target problem. Finally, we compare good and poor operating parameters by applying 6-bit encoding with our synaptic TFT as data reduction/preprocessing for handwriting classification tasks.

## 2. Methods

### 2.1. Device Fabrication

The $In_2O_3/Al_2O_3$ synaptic TFTs are fabricated similarly to previous publications [24]. Precursor solution for the $Al_2O_3$ gate dielectric is prepared by dissolving 0.4M $Al(NO_3)_3 \cdot 9H_2O$ in 2-methoxyethanol (2-MOE) and stirring uncapped overnight at 80°C. Fresh 2-MOE is added to replace evaporated solvent and the solution is filtered through a 0.22 μm PTFE filter before use. Commercial ITO-coated glass (Kintec) is used as a substrate and gate metal, which are cleaned with detergent, acetone, IPA, and DI water followed by 10 minutes of UV-ozone (UVO) exposure. The $Al_2O_3$ precursor solution is spin-coated onto the substrate at 3000 rpm for 30 seconds, then dried at 90°C for 2 minutes. The precursor film then undergoes UVO exposure for 10 minutes, and a $2^{nd}$ coat of precursor film is deposited by the same procedure. The dielectric film is finally annealed on a hotplate at 250°C for 1 hour, for a final $Al_2O_3$ thickness of ~80 nm.

Precursor solution for the $In_2O_3$ semiconductor channel is prepared by dissolving 0.2M $In(NO_3)_3 \cdot 3H_2O$ in 2-MOE and stirring capped overnight at ambient temperature. The solution is filtered through a 0.22 μm PTFE filter before use and deposited in a similar manner to the dielectric. The $In_2O_3$ precursor film is exposed to UVO for 10 minutes through an Invar shadow mask to define the semiconductor channel area, and unexposed regions of the films are removed by rinsing with a solution of methanol/deionized-water/acetic-acid (15:5:1). The patterned semiconductor film is then annealed by the same procedure as the dielectric for a final $In_2O_3$ thickness of ~20 nm. Aluminum source and drain top contacts are deposited by thermal evaporation through a shadow mask. The result is a bottom-gate, top-contact TFT device shown schematically in Figure 2(a). TFT devices have a channel length of 200 μm and a channel width of 1000 μm.

### 2.2. Electrical Characterization

Transfer curve ($I_D$-$V_G$) measurements are performed using a Keithley 4200A semiconductor characterization system. $I_D$-$V_G$ measurements are taken with a drain bias of $V_{DS}$ = 3V. Pulsed transistor measurements are performed using a custom setup to measure transient device response under electrical stimulation, as shown in our previous work [12]. An Agilent 81110A pulse generator is used to apply voltage pulses to the gate and a fixed voltage to the drain. A Stanford Research Systems SR570 low-noise current preamplifier is used to measure readout current ($I_{Read}$) at the source. A Tektronix DPO 5104 digital oscilloscope is used to acquire the device's time-dependent current output. To ensure a consistent initial state across measurements, a 1-second negative bias ($V_G$ = -3V, $V_{DS}$ = -2V) is applied between measurements to clear residual charges. Additionally, the device is held constant at the base gate voltage and drain voltage of the condition being tested for ~300 ms before starting the $V_G$ pulse train.

### 2.3. Bayesian Optimization & Transfer Learning

The transient response of a synaptic TFT to binary pulse stream input is determined by 5 operating parameters: baseline gate voltage ($V_{G_Base}$), gate pulse amplitude ($V_{G_Amp}$), drain bias voltage ($V_D$), pulse period, and duty cycle, shown schematically in Figure 2(a). These parameters constitute a 5-dimensional input space for optimizing TFT operation, with $>10^7$ possible combinations (Table S1). The goal of TFT operation is to produce distinct $I_{Read}$ in response to each possible set of binary input pulses for a given number of bits, exemplified for a subset of 4-bit pulses in Figure 2(b). For an $m$-bit input, the $2^m$ possible output states after the final pulse are most clearly distinguished when the normalized separation $c_i = (I_{i+1} - I_i)/I_{\text{max}}$ between output states $i$+1 and $i$ are all equal. To quantify distinguishability, we utilize the normalized geometric mean of the separation between output states ($G_S$) to compare the effect of pulse parameters,

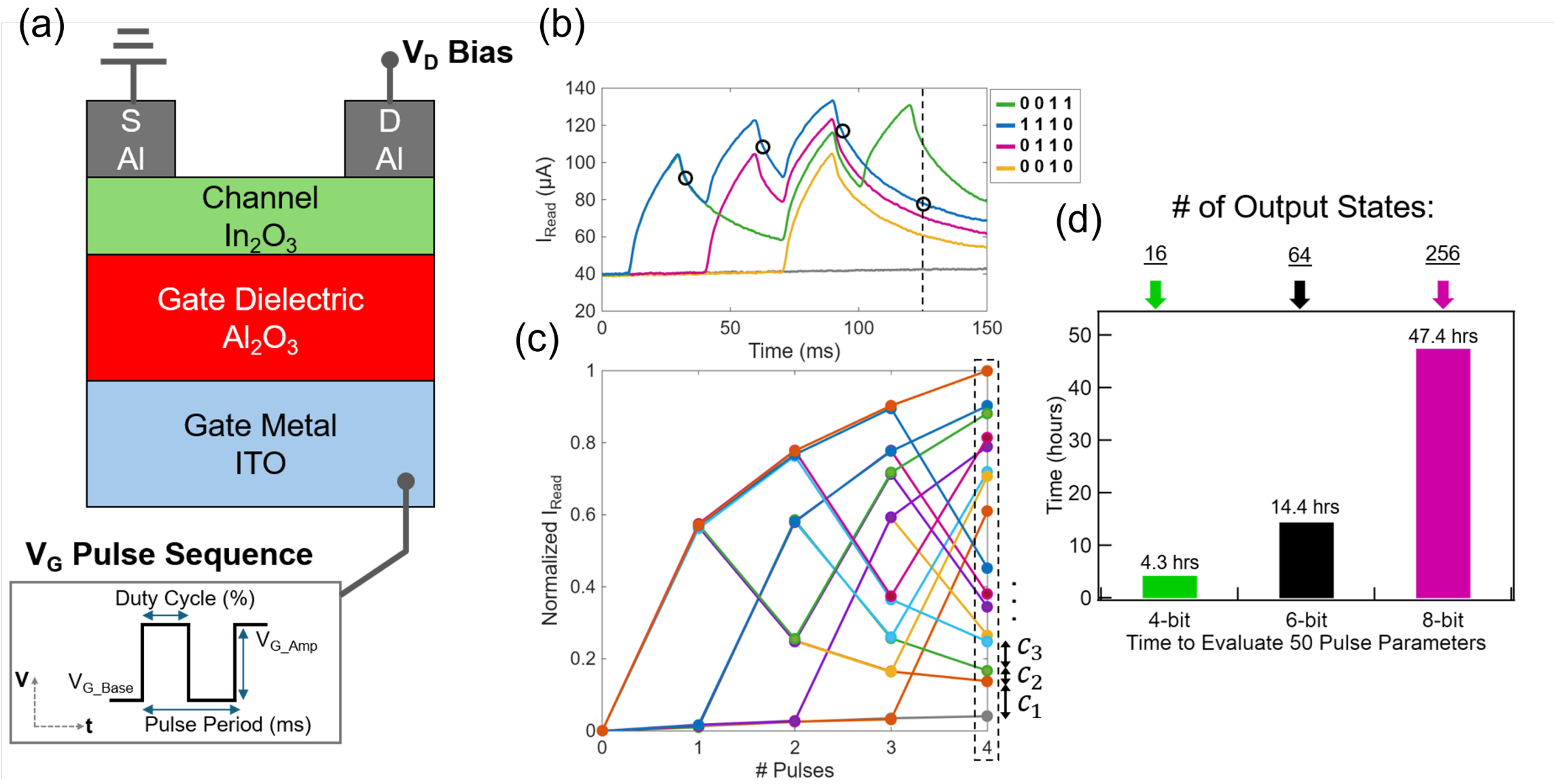

**Figure 2.** (a) Synaptic TFT device schematic with $V_G$ pulse stream. (b) Measured channel current $I_{Read}$ for a subset of four binary 4-bit inputs, black circles represent points at which $I_{Read}$ is extracted for (c) output states of all 16 possible input sequences. (d) Comparison of average measurement time to evaluate 50 sets of pulse parameters for different numbers of input bit encoding.

$$G_S = n \times \left(\prod_{i=1}^{n} c_i\right)^{1/n}, n = \begin{cases} 15, for\ 4\ bits \\ 63, for\ 6\ bits \\ 255, for\ 8\ bits \end{cases} \quad (1)$$

where $n = 2^m - 1$ is the number of spaces between outputs, shown in Figure 2(c). This metric yields $G_S = 0$ if $I_{Read}$ is the same for any two inputs, and $G_S = 1$ for the ideal case of perfectly evenly spaced outputs. Because the number of possible output states scales as $2^m$, the amount of data (and measurement time) required to identify the optimal pulse parameters that maximize $G_S$ also scales as $2^m$. Figure 2(d) shows average experimental measurement times for evaluating 50 different pulse conditions for 4-bit, 6-bit, and 8-bit encoding, which roughly follows $O(2^m)$ scaling. To reduce experimental cost, we propose and test a transfer learning framework that use the cheaper-to-evaluate 4-bit encoding as the source task and the more costly 6-bit encoding as the target task.

Optimization of the source task (4-bit encoding) is carried out using a standard procedure for Single-Task Gaussian process (STGP) regression BO. We begin with 20 input pulse parameter conditions in 5 dimensions generated by the pseudorandom space-filling algorithm Latin hypercube sampling (LHS), evaluate each for 4-bit $G_S$, and train a Gaussian process regression (GPR) surrogate model to represent the input-output relationship. We then use a batch upper confidence bound (qUCB, β=2.0) acquisition function [25,26] to generate a batch of $q = 5$ new suggested pulse parameter conditions to evaluate. These are measured, and the surrogate model is updated before generating the next batch of conditions. This process iterates until all suggested conditions measure within ~1 standard deviation of the GPR prediction, indicating model convergence.

Optimization of the target task (6-bit encoding) begins by initializing the space with 10 evaluations with which to train the surrogate model. We implement two initialization methods for the target task: a reduced LHS of 10 conditions (“LHS start”) or evaluating the top-10-performing conditions from the 4-bit task (“Top-10 start”). We use a Multi-Task Gaussian process (MTGP) regression as the new surrogate, trained on both source- and target-task data, with an intrinsic coregionalization model (ICM) to model the correlations between the two tasks. We then apply the qUCB acquisition function to the target-task model from the MTGP to generate a batch of $q = 3$ new suggested pulse parameter conditions, which we experimentally evaluate to update the model. This process is repeated until the model converges.

Optimization of a new device follows a similar procedure; only now data for 4-bit encoding and 6-bit encoding from the first device serve as two source tasks, and the target task is 6-bit encoding on the new device, for a 3-task MTGP.

All GPRs, qUCB acquisition function, and BO workflows are implemented in Python using the BoTorch library [27]. All input-domain values are normalized to the unit cube, and all output values are standardized prior to GPR fitting. All GPRs utilized the Matérn kernel with automatic relevance detection (ARD) with the smoothness parameter $\nu = 5/2$. GPRs trained on synthetic function evaluations are fitted using inferred homoskedastic noise. GPRs trained on experimental data are fitted using fixed heteroskedastic noise based on measurement standard deviations.

### 2.4. Benchmark Classification Tasks

The MNIST dataset [28] of 70,000 images (60,000 training images and 10,000 test images) of handwritten digits 0-9 is used to quantitatively compare TFT operating parameters through classification using an artificial neural network (ANN). The 28x28 pixel center-of-mass-centered images are recentered by bounding box, cropped to 24x24 pixels, normalized to intensity 1.0, and binarized with a threshold of 0.5. Each 576-pixel image is converted into 96 sequential binary pulse streams that serve as input to the synaptic TFT. The resulting TFT output is then used as input to a 96 × 64 × 10 ANN, with 10 outputs corresponding to each digit class from “0” through “9”. Neural network training and validation are implemented in Python using the Scikit-learn library with the MLPClassifier class. The models used a single hidden layer of 64 neurons and a rectified linear unit activation function. Models are trained using the ‘Adam’ optimizer. Additionally, we test the more challenging EMNIST Letters dataset [29] of 145,600 handwritten characters “A/a”-“Z/z” (124,800 training images and 20,800 test images) and the Kuzushiji-MNIST dataset [30] of 70,000 handwritten hiragana characters (60,000 training images and 10,000 test images) using similar procedures. These results are included in the supplementary information.

## 3. Results

### 3.1. Transfer Learning with 5-D Synthetic Functions

Before applying MTGP BO to a real experimental problem, it is useful to develop a strategic approach, *i.e.*, how many source function evaluations to obtain, the best way to evaluate the source, and how to initiate the transfer learning from source data to the BO of the target task. Testing on 1, 2, 3, 4, and 5-dimensional synthetic functions indicates that a reasonable minimum of 10 evaluations per dimension for the source task is necessary for target task optimization, with fewer source evaluations increasing the number of target evaluations needed for optimization, and more source evaluations showing minimal improvement in the number of target evaluations needed for optimization. Details are given in supporting information under “Transfer learning with 2-D synthetic function”, along an example for the 2-dimensional Branin function in Figure S1.

To prepare for our particular experimental case, we first simulate transfer learning using a pair of correlated (Pearson correlation = 0.86) synthetic 5-dimensional functions with known optima to objectively compare the learning rate of different strategies (details given in supporting information). Two methods for mapping the source function are tested. The first method uses 50 samples generated by LHS to evenly map the source-function domain, which is commonly used in transfer learning literature [23]. The second method begins with 20 samples generated by LHS and conducts STGP BO in batches of 5 conditions over 6 rounds, for a total of 50 source function evaluations. This approach aims to collect more information near the source optimum, which is expected to be near the target optimum in domain space given how positively correlated the two functions are.

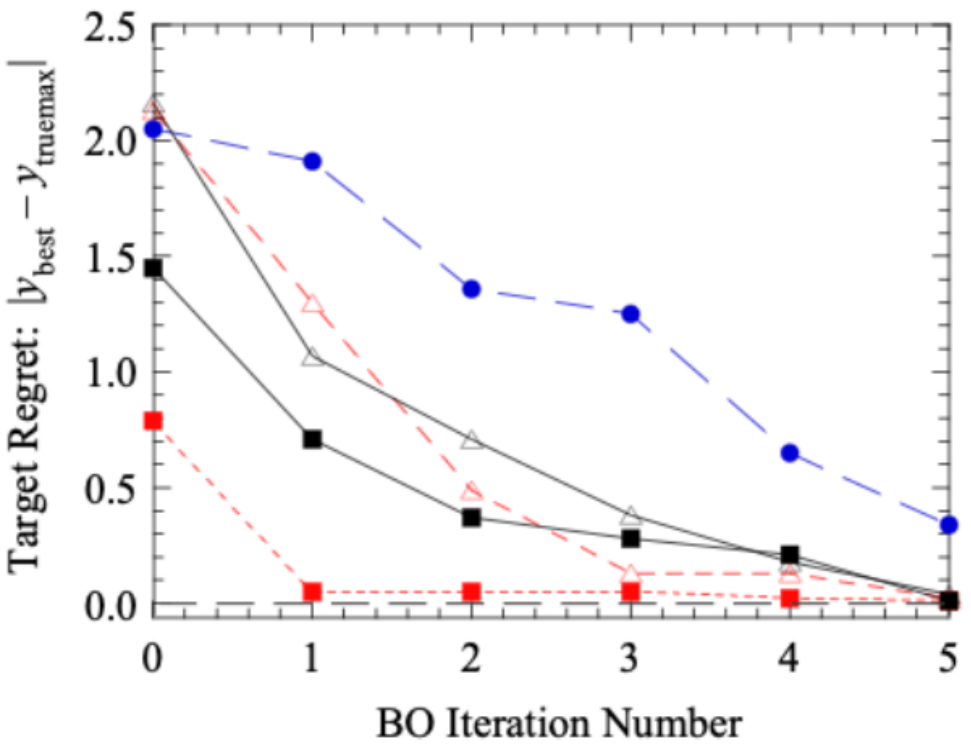

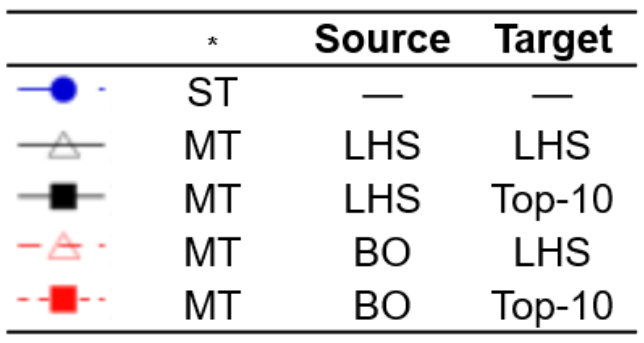

| | * | Source | Target |
|---|---|---|---|
| | ST | — | — |
| | MT | LHS | LHS |
| | MT | LHS | Top-10 |
| | MT | BO | LHS |
| | MT | BO | Top-10 |

*ST – Single-task; MT – Multi-task

**Figure 3.** Comparing transfer learning approaches using synthetic 5-D Hartmann function.

All 50 source evaluation data points are used in the MTGP BO of the target task. We test two methods for initializing the target MTGP BO process. The first method initially evaluates the target function at a reduced set of 10 LHS input points to evenly explore the domain space. The second method initiates the target task by using the 10 input points that produce the highest output values in the source task. For both initialization methods, MTGP BO then proceeds to optimize the target function in batches of 3 new input conditions over 5 rounds, for a total of 25 target function evaluations.

Figure 3 compares STGP BO of the target task without transfer learning against each combination of MTGP BO strategies in terms of simple regret with respect to the known true optimum of the target function over the course of iterations. It is clear that STGP performs worse than any MTGP approaches. The comparison of MTGP BO strategies in Figure 3 presents two findings: firstly, initializing the target with the top 10 source points (solid symbols) yields better starting regret than initializing with 10 point picked by LHS (open symbols) independent of how the source task is evaluated; secondly, optimizing the source prior to transfer learning (red lines) leads to a faster rate of optimization than only using LHS to map the source function (black lines). Additionally, we learn from this 5-D synthetic data study that, by utilizing the 50 source evaluation data points (10 per dimension) via MTGP BO, it is sufficient to use only half as many evaluations of the target function (25 points in the case of 5-D) in order to reach the target optimum. Illustrative comparison of each method in a 2-dimensional representation is shown in the supporting information Figure S2. We use these findings to plan our strategic approach for real experimental implementation.

### 3.2 Transfer Learning to Optimize TFT Operating Parameters

Based on synthetic function tests of transfer learning, we limit our experimental approach to using the optimized source function rather than LHS only (BO detailed in supporting information Figure S3). From this initial dataset, consisting of 50 evaluations of the source task, we experimentally compare the two approaches of initializing target-task optimization for transfer learning.

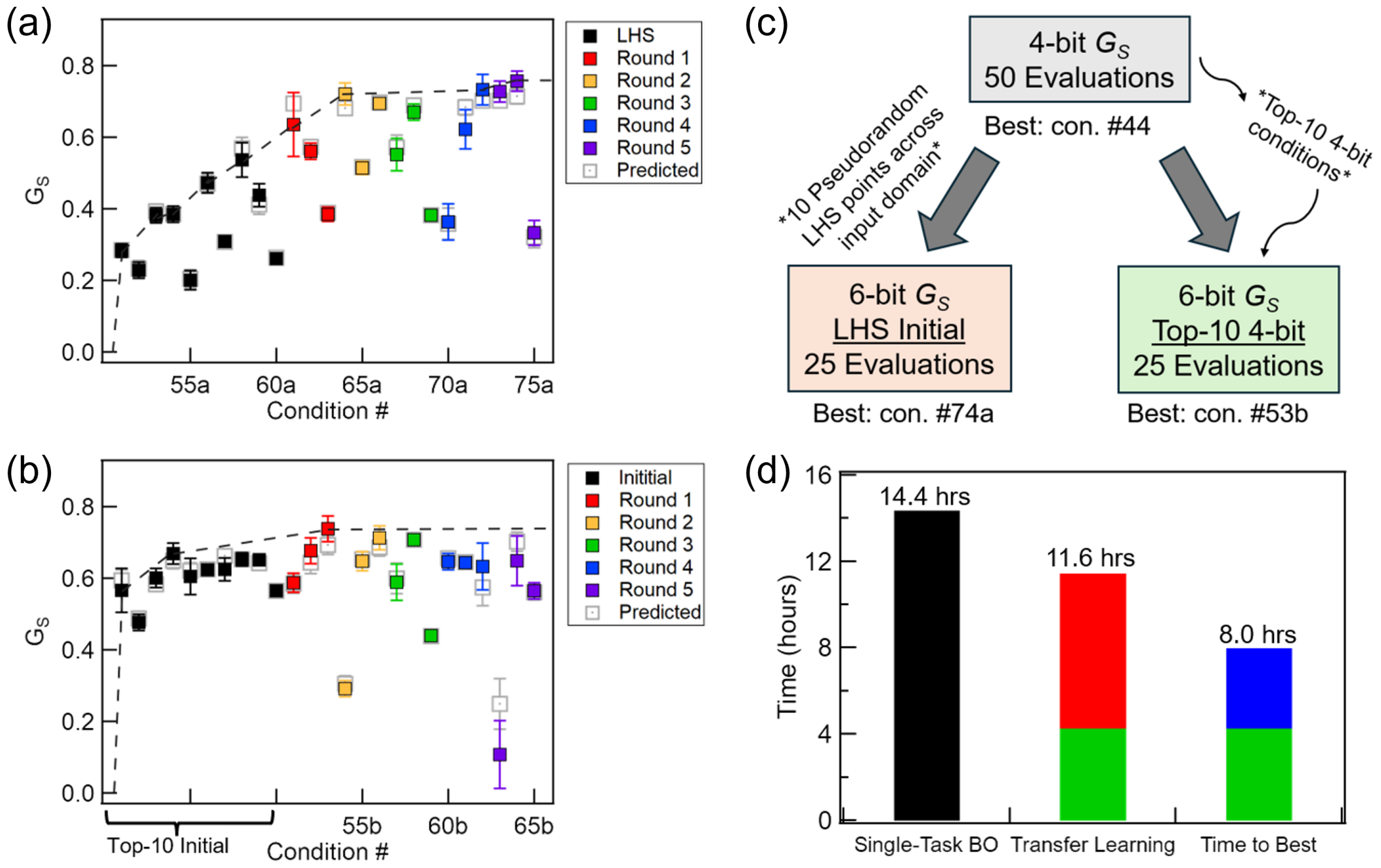

**Figure 4.** Evolution of 6-bit (target) $G_S$ with transfer learning optimization for (a) initializing target task with LHS, and (b) initializing target task with the top-10 source task conditions. “Predicted” refers to final GP model predictions of each input condition. (c) Schematic of transfer learning framework with different initialization methods. (d) Comparison of measurement time required to optimize 6-bit $G_S$ using STGP (black – 50 evaluations of 6-bit $G_S$) versus MTGP transfer learning (green – 50 evaluations of 4-bit $G_S$; red – 25 evaluations of 6-bit $G_S$), as well as time to reach the optimal condition for the target task (blue – 13 evaluations of 6-bit $G_S$ needed to reach optimum condition #53b).

Figure 4(a) shows the improvement in target task $G_S$ over iterations when starting with 10 conditions picked by LHS (final model landscape shown in supporting information Figure S4). Unsurprisingly, the LHS conditions vary substantially in performance. Subsequent batches of 3 conditions picked by BO using the MTGP trained on source and target data continue to improve the maximum attained $G_S$ until reaching an optimum with condition #74a ($G_S = 0.76 \pm 0.03$). Figure 4(b) shows the result of using the top-10 performing source task input parameters, instead of LHS, to start target optimization (final model landscape shown in supporting information Figure S5). These conditions are much less varied in output and generally perform better than LHS. Subsequently, BO quickly finds an optimum within the first suggested batch with condition #53b ($G_S = 0.74 \pm 0.04$) and continues to explore with multiple near-optimum conditions. Figure 4(c) schematically summarizes the data utilized in each task’s model and knowledge transfer. A MTGP with completed optimization is trained on 50 evaluations of the source task 4-bit $G_S$ and 25 evaluations of the target task 6-bit $G_S$. However, the MTGP initialized with the top 10 source conditions reaches optimum after only a single round of target BO, whereas the MTGP initialized with LHS takes 5 rounds of target BO to reach optimum, which is in line with the trend seen earlier for synthetic data in Figure 3.

The benefit of transfer learning over traditional Single-Task BO for the target can be easily quantified by comparing the time required to acquire the training data. Figure 4(d) compares the measurement time needed to evaluate 50 source task conditions plus 25 target task conditions in MTGP with that for evaluating 50 target task conditions as in STGP, resulting in

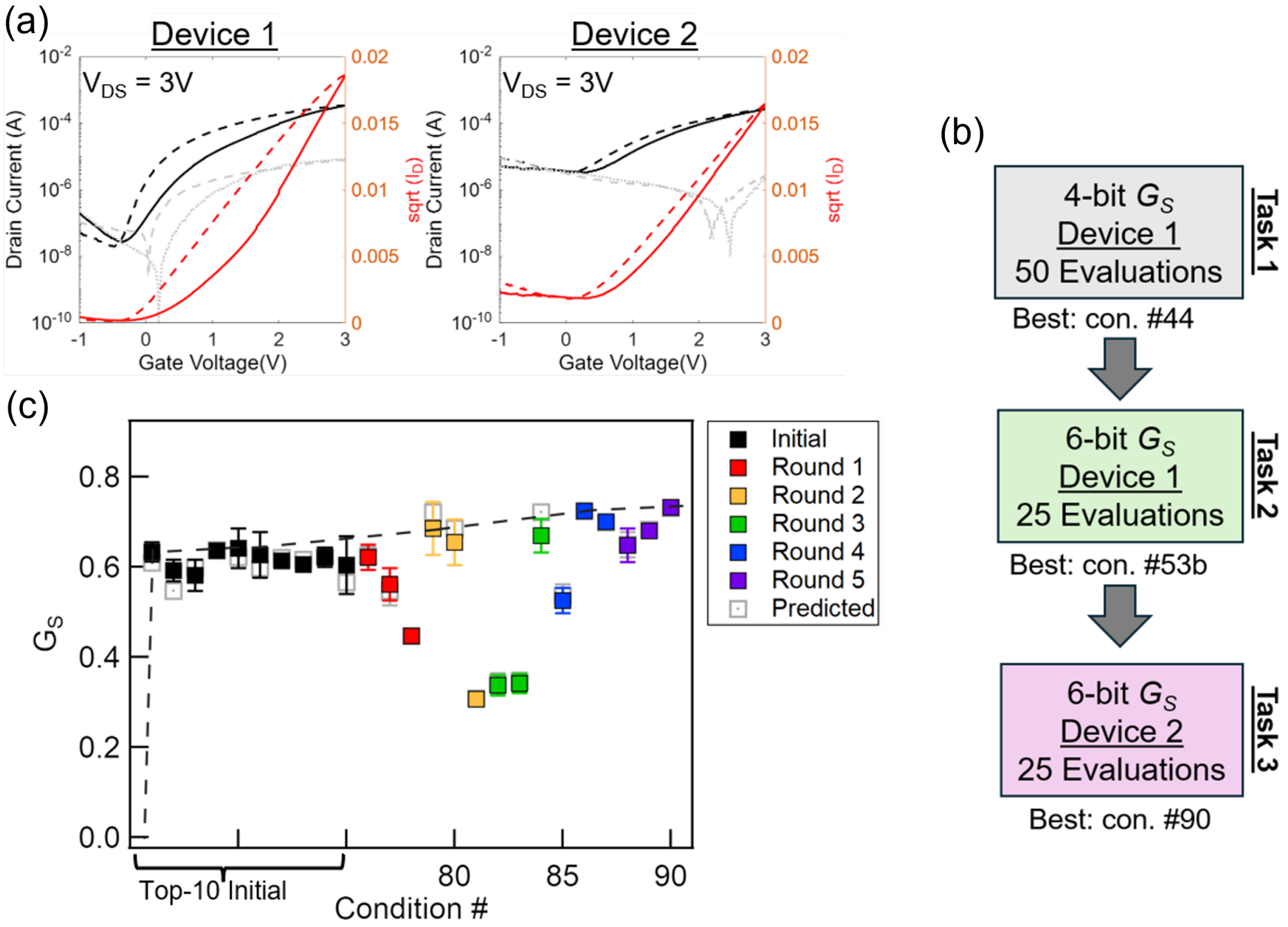

**Figure 5.** (a) Transfer curves for the two TFT devices used in transfer learning (black – drain current, gray – gate current). Solid lines indicate forward sweep, while dashed lines indicate reverse sweep. (b) Schematic of transfer learning framework for applying existing model to a new device. (c) Evolution of 6-bit $G_S$ for ‘Device 2’ with transfer learning optimization. “Predicted” refers to final GP [illegible]

~2.8 measurement hours saved (~20% reduction) using the transfer learning approach. Figure 4(d) also shows the measurement time to reach optimum for the fastest-performing strategy of top-10 initialization (~44% reduction from Single-Task BO).

We further extend the transfer learning framework by using data from our first device to directly optimize a different device with a similar but not identical transistor response. Figure 5(a) shows the transfer curves for the first device (“Device 1”) and the new device (“Device 2”): Device 2 exhibits a narrower hysteresis window and a smaller on/off ratio than Device 1. Device 2 also exhibits a lower saturation threshold voltage ($V_{Th}$) of 0.6V compared to Device 1’s 0.9V threshold voltage ($V_{Th}$ is determined from linear extrapolation of $I_D^{1/2}$ between $V_G$ = 2 V and 2.5 V to zero). We construct a 3-task MTGP, using the 50 4-bit and 25 6-bit data points from Device 1 as two source tasks, and treating the 6-bit data in Device 2 as the target task, as shown schematically in Figure 5(b). We opt to use the source data from the top-10-source-points initialization model because it reached the optimum faster, and we apply the same top-10-source-points initialization in the new target. As illustrated in Figure 5(c), BO yields slow improvement in $G_S$ until reaching an optimum comparable with that of Device 1 after 5 rounds with condition #90 ($G_S = 0.732 \pm 0.004$). The final model for all 3 tasks is shown in supporting information Figure S6.

Table 1 compares the optimum reached by each model. Importantly, the optima reached for Device 1 using the two target-task initialization strategies are similar not only in their output $G_S$, but also in their location within the explored input parameter domain. More explicitly, conditions #74a and #53b are separated by a Euclidean distance of only 0.097 in the normalized 5-dimensional unit cube explored, suggesting the optimal input parameters for both 4-bit and 6-bit operations are essentially the same for a given device. In contrast, the optimum reached for Device 2 has a similar output $G_S$ to Device 1, but Device 2’s optimal input parameters are significantly shifted. Conditions #53b and #90 are separated by a Euclidean distance of 0.444 in the normalized 5-dimensional unit cube. Most significant is the difference in optimal $V_{G_Base}$ and $V_{G_Amp}$ between Device 1 and Device 2, which is physically understandable due to Device 2 having a lower threshold voltage.

**Table 1.** Optimal conditions for 6-bit $G_S$ obtained from each run of transfer learning.

| Condition / Model | $V_{G_Base}$ | $V_{G_Amp}$ | $V_D$ | Pulse Period | Duty Cycle | Measured 6-bit $G_S$ |
| --- | --- | --- | --- | --- | --- | --- |
| #74a / LHS-Start | 1.2 V | 2.4 V | 0.8 V | 30 ms | 77% | 0.76 ± 0.03 |
| #53b / Top-10-Start | 1.2 V | 2.4 V | 1.0 V | 30 ms | 80% | 0.74 ± 0.04 |
| #90 / Device 2, Top-10-Start | 1.0 V | 1.7 V | 0.7 V | 30 ms | 72% | 0.74 ± 0.00 |

Increasing the number of bits encoded using the synaptic TFT increases its capacity for signal preprocessing and data reduction. We therefore test our device for 8-bit encoding (Figure S7) using our optimized condition #53b, which produces an 8-bit $G_S = 0.52 \pm 0.01$, and a poor performing condition, #55a, which produces an 8-bit $G_S = 0.15 \pm 0.03$. While not conclusive, this result suggest that the optimal operating conditions can be extended to higher bit operations. However, evaluating the S/N ratio for transient TFT output shows that the 64 final $I_{Read}$ for condition #53b are separated by an average of $\Delta I_{Read} = 0.79$ μA for 6-bit encoding, and average $\Delta I_{Read} = 0.19$ μA for 8-bit encoding, while underlying measurement noise has a spread of $I_{Noise} = 0.42$ μA (Figure S8). This suggests that 8-bit outputs can be confused due to noise, while 6-bit encoding produces fully separable output states.

### 3.3 Classification Tests

To validate the benefit of optimizing synaptic TFT operating parameters with this transfer learning approach, we apply simulated 6-bit encoding to a benchmark machine learning problem: MNIST handwritten digit classification. Using a procedure adapted from [31], we convert each image into a series of binary pulses that act as TFT input, and use the resulting output to train and validate an ANN. This process, illustrated schematically in Figure 6(a), reduces the number of input features, and thus the number of network weights that need to be trained, by a factor of 6 with respect to using the unprocessed images directly as input to the network. We directly compare using our optimal condition #53b, with TFT output shown in Figure 6(b), with a poorly performing condition #55, with TFT output shown in Figure 6(c). Using the same ANN training procedure, condition #53b yields a classification accuracy of 93.6% on untrained test images (Figure 6(d)), while condition #55a yields 88.9% (Figure 6(e)). The fact that both conditions are not more different in classification accuracy can be attributed to unbalanced use of the 64 output states of the TFT. As shown in Figure S9, the overwhelming majority of binary pulse streams fed into the TFT when encoding the MNIST dataset are “000000”, and even overlooking that aspect, several input sequences occur with high frequency while most are hardly ever encountered. Nevertheless, this demonstration shows that even in a simple benchmark test, optimizing TFT operating parameters can perform better in machine learning tasks, and this effect is expected to be more pronounced with increasing data complexity. Additionally, we apply the same classification procedure to the more challenging EMNIST dataset of handwritten letters, shown in Figure S10, and KMNIST dataset of handwritten hiragana, shown in Figure S11. For EMNIST, 6-bit encoding with condition #53b yields a classification accuracy of 86.4% on untrained test images, while condition #55a yields 84.4%. For KMNIST, 6-bit encoding with condition #53b yields a classification accuracy of 82.2% on untrained test images, while condition #55a yields 79.6%. Training and test classification accuracies for all three datasets are shown together in Table S2.

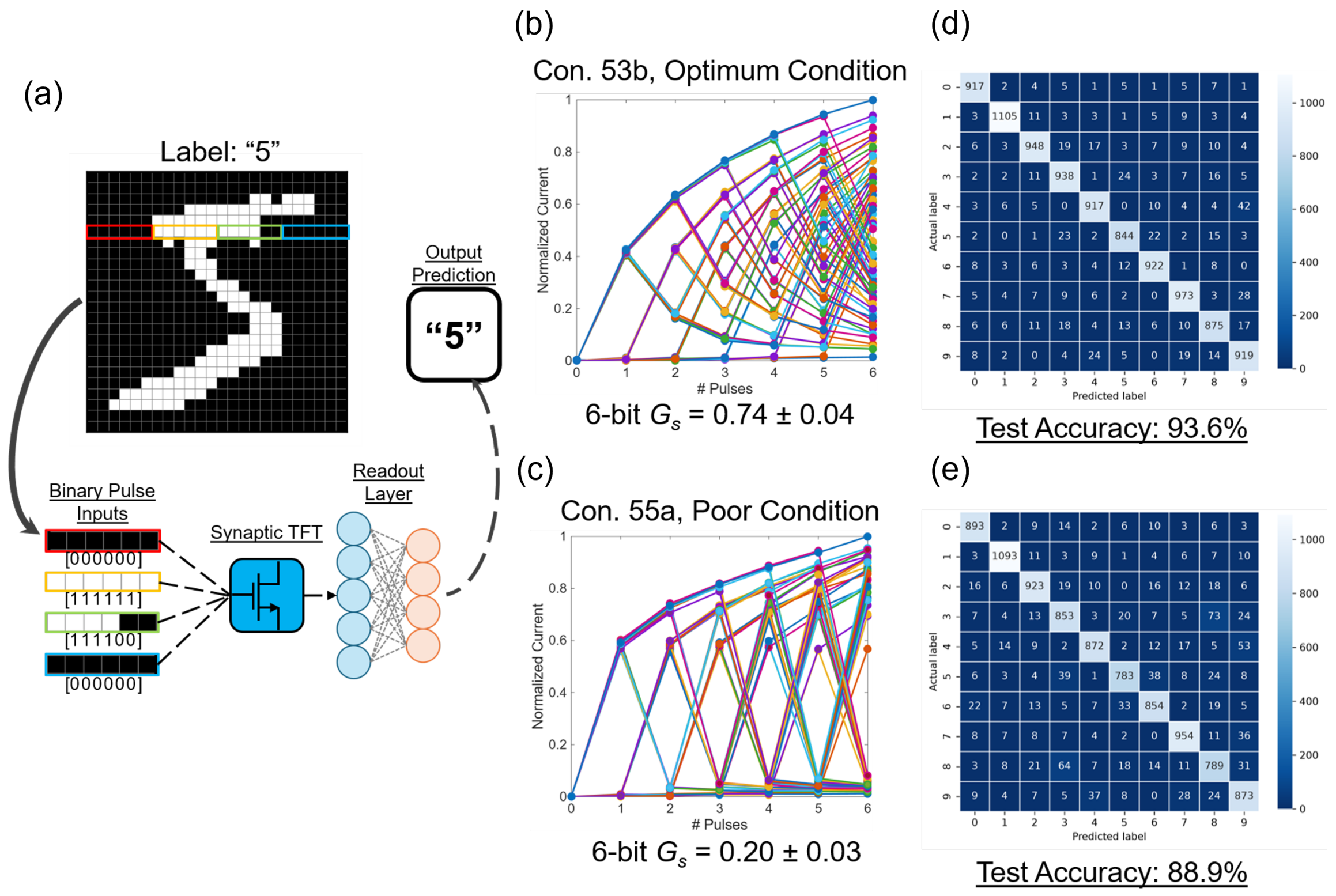

**Figure 6.** (a) Schematic of classifying MNIST handwritten digits for benchmarking. Normalized device output for the optimum condition (b) and a poor performing condition (c). Confusion matrices for classification models trained using the optimum condition (d) and poor condition (e) and their accuracy on the test data.

## 4. Conclusion

In conclusion, we introduced a transfer learning framework to efficiently optimize synaptic TFT operating parameters. We tested and evaluated this framework using both synthetic functions and experimental data to establish best practices for transfer learning: performing Bayesian optimization on the source task and applying the top-performing source conditions to initiate the target task optimization. We demonstrated efficient optimization and time saving both on a single device, by encoding a larger number of bits, and on a new device. Finally, we compare how operating conditions used to encode input data affect the accuracy of classification tasks. The framework presented here is not limited to the device type used in this paper; it applies to optimizing any multi-dimensional engineering problems in which scaling complexity is desired but with increased optimization cost.

## Code and Data Availability

Code and data are available on GitHub at github.com/UTD-Hsu-Lab/Transfer-Learning.

## Acknowledgements

We thank M. Moayedi for performing profilometry measurements. This material is based upon work supported by the Air Force Office of Scientific Research under award number FA2386-24-1-4041. B. D. acknowledges support from the Excellence in Education Fellowship from the Erik Jonsson School of Engineering and Computer Science, The University of Texas at Dallas. J. W. P. H. acknowledges the support of the Texas Instruments Distinguished Chair in Nanoelectronics.

**Supplementary Information**

# Transfer Learning Framework for Data-Efficient Optimization of Synaptic Transistor Operation

Benius Dunn[1], Lily Spencer[1], Mark Lee[2], Julia W. P. Hsu[1,*]

1. Department of Materials Science and Engineering, The University of Texas at Dallas, Richardson, Texas 75080, USA
2. Department of Physics, The University of Texas at Dallas, Richardson, Texas 75080, USA

* Corresponding Author. Email: jwhsu@utdallas.edu

**Table S1.** Ranges and increments for TFT pulse operating parameters.

| Variable | Minimum Value | Maximum Value | Increment | Total # of values |
| --- | --- | --- | --- | --- |
| Baseline Gate Voltage (V) | 0.6 | 2.4 | 0.1 | 19 |
| Gate Pulse Amplitude (V) | 0.6 | 2.4 | 0.1 | 19 |
| Drain Bias Voltage (V) | 0.6 | 3.0 | 0.1 | 25 |
| Pulse Period (ms) | 30 | 100 | 1 | 71 |
| Duty Cycle (%) | 20 | 80 | 1 | 61 |

## Transfer learning with 2-dimensional (2-D) synthetic function

Testing transfer learning requirements for source evaluations, using the 2-D Branin function as the target objective (expensive to evaluate),

$$f_T(\boldsymbol{x}) = -\left(z_2 - \left(\frac{5.1}{4\pi^2}\right) z_1^2 + \left(\frac{5}{\pi}\right) z_1 - 6\right)^2 - (10)\left(1 - \left(\frac{1}{8\pi}\right)\right)\cos(z_1) - 10$$

$$\boldsymbol{x} \in [0,1]^2; \; z_1 \equiv 15\, x_1 - 5, \; z_2 \equiv 15\, x_2$$

Which has three degenerate maxima at,

$$\boldsymbol{x}_{\text{max}} \; (0.1239, \; 0.8183), (0.5428, \; 0.1517), (0.9616, \; 0.1650)$$

$$y_{\text{max}} = -0.3979$$

And peak-to-peak amplitude $\Delta y = 307.72$

And as the source objective (cheap to evaluate), we use a modified variant of the 2-D Branin function,

$$f_S(\boldsymbol{x}) = -(0.61)(z_2 - (0.142) z_1^2 + (1.08) z_1 - 6.8)^2 - (8)\big(1 - (0.045)\big)\cos(z_1) - 8$$

$$\boldsymbol{x} \in [0,1]^2; \; z_1 \equiv 15\, x_1 - 5, \; z_2 \equiv 15\, x_2$$

These two 2-dimensional functions have a Pearson correlation coefficient of $r = +0.781$

Source function evaluations ($N_{\text{source}} = 10, 20, 40$) are performed with $\boldsymbol{x}$-values chosen by LHS. Single-task GP and multi-task GP regression models are constructed with target function evaluations ($N_{\text{target}}$ = 2-10) with $\boldsymbol{x}$-values chosen by LHS. Multi-task GPR models also include the previous $N_{\text{source}}$ evaluations of the source function as a separate task. Figure S1(a) compares the fitting of single-task vs multi-task GPR models for a subset of $N_{\text{target}}$ in the case of $N_{\text{source}} = 20$. Figure S1(b) compares performance in terms of error between model and ground truth, showing that $N_{\text{source}} = 20$ is noticeably better than $N_{\text{source}} = 10$, while $N_{\text{source}} = 40$ gives negligible improvement.

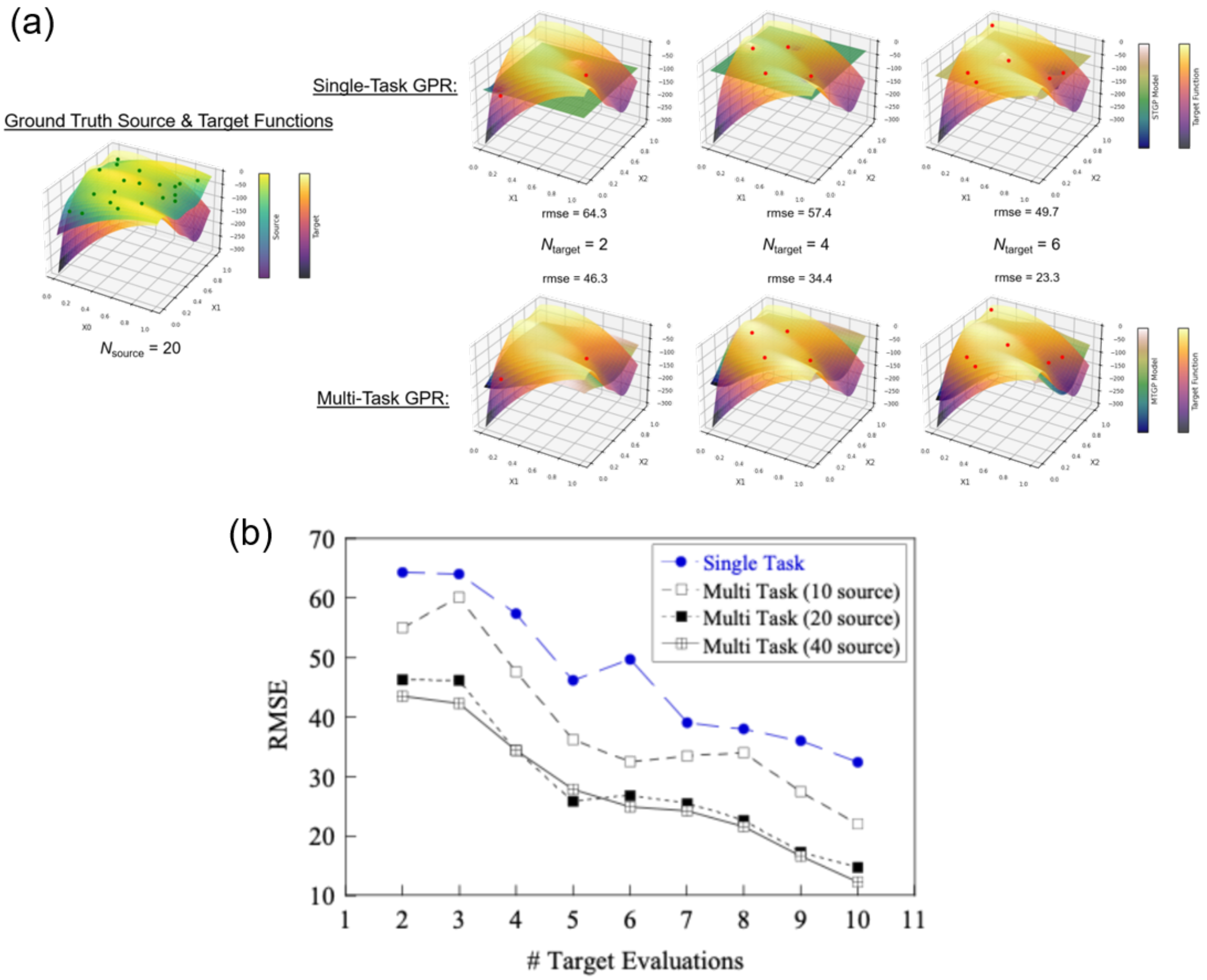

**Figure S1.** (a) Ground truth and fitted GPR models for the case of $N_{source} = 20$ (10 per dimension) and a subset of $N_{target}$. (b) Root mean square error between fitted GPR model and ground truth as a function of the number of target function evaluations for different numbers of source evaluations: 10 source corresponding to 5 per dimension, 20 source corresponding to 10 per dimension, and 40 source corresponding to 20 per dimension.

## Transfer learning with 5-D synthetic function

To test transfer learning Bayesian optimization for a 5-dimensional problem, the same number of dimensions as our experimental problem, we use a modified version of the Hartmann 6-dimensional function commonly used in optimization testing. For the target task in our simulation, we use the following Hartmann “5-D” function,

$$f_T(\boldsymbol{x}) = \sum_{i=1}^{4} \alpha_i \exp\left(-\sum_{j=1}^{3} A_{ij}\left(x_j - P_{ij}\right)^2\right)$$

$$\boldsymbol{x} = [x_1,\ x_2, x_3, x_4, x_5, 0.6573] \in [0,1]^5$$

$$\boldsymbol{\alpha} = (1.0,\ 1.2,\ 3.0,\ 3.2)^T$$

$$\boldsymbol{A} = \begin{pmatrix} 10 & 3 & 17 & 3.5 & 1.7 & 8 \\ 0.05 & 10 & 17 & 0.1 & 8 & 14 \\ 3 & 3.5 & 1.7 & 10 & 17 & 8 \\ 17 & 8 & 0.05 & 10 & 0.1 & 14 \end{pmatrix}$$

$$\boldsymbol{P} = 10^{-4} \begin{pmatrix} 1312 & 1696 & 5569 & 124 & 8283 & 5886 \\ 2329 & 4135 & 8307 & 3736 & 1004 & 9991 \\ 2348 & 1451 & 3522 & 2883 & 3047 & 6650 \\ 4047 & 8828 & 8732 & 5743 & 1091 & 381 \end{pmatrix}$$

And as the source task, we use the following variant,

$$f_S(\boldsymbol{x}) = \sum_{i=1}^{4} \alpha_i \exp\left(-\sum_{j=1}^{3} A_{ij}\left(z_j - P_{ij}\right)^2\right)$$

$$\boldsymbol{x} = [x_1,\ x_2, x_3, x_4, x_5, 0.6573] \in [0,1]^5$$

$$\boldsymbol{z} = \boldsymbol{x} + (0.12,\ 0.09,\ 0.055,\ -0.11,\ -0.082,\ 0)$$

$$\boldsymbol{\alpha} = (1.02,\ 1.18,\ 2.80,\ 3.40)^T$$

$$\boldsymbol{A} = \begin{pmatrix} 9.7 & 3.2 & 15 & 3.8 & 1.4 & 8.24 \\ 0.04 & 9.7 & 15 & 0.13 & 8.24 & 13.75 \\ 3.2 & 3.8 & 1.4 & 9.7 & 15 & 8.24 \\ 15 & 8.24 & 0.04 & 9.7 & 0.11 & 13.75 \end{pmatrix}$$

$$\boldsymbol{P} = 10^{-4} \begin{pmatrix} 1292 & 1756 & 5169 & 99 & 8422 & 5714 \\ 2329 & 4545 & 8007 & 3906 & 1105 & 9002 \\ 2018 & 1641 & 3332 & 2673 & 3257 & 6874 \\ 3847 & 8128 & 8922 & 5513 & 1226 & 400 \end{pmatrix}$$

These two 5-dimensional functions have a strong Pearson correlation coefficient of $r = +0.856$.

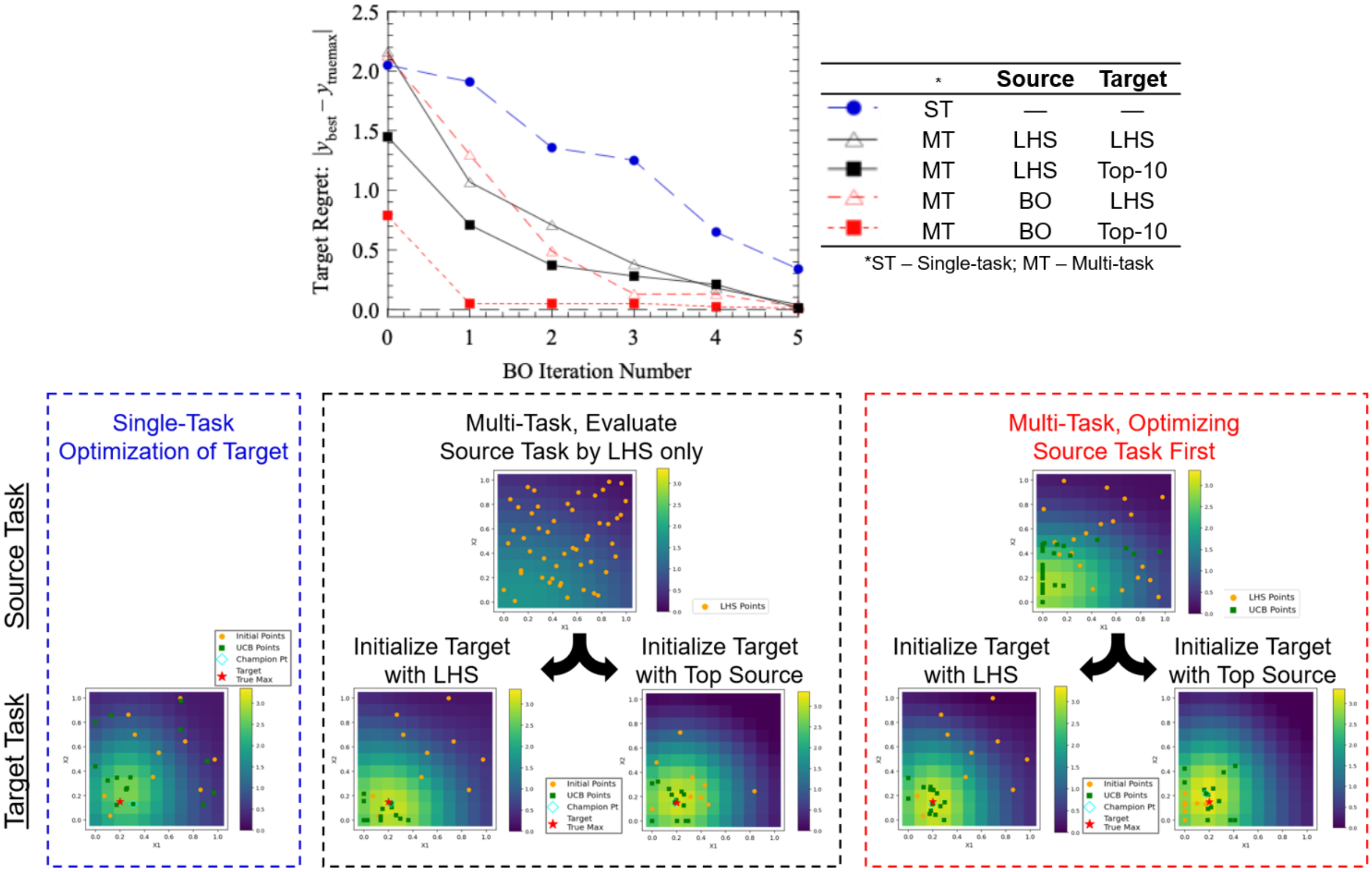

| | * | Source | Target |
| --- | --- | --- | --- |
| | ST | — | — |
| | MT | LHS | LHS |
| | MT | LHS | Top-10 |
| | MT | BO | LHS |
| | MT | BO | Top-10 |

*ST – Single-task; MT – Multi-task

**Figure S2.** Comparing transfer learning approaches with synthetic 5-D Hartmann function. Showing only $X_1$ vs $X_2$ for demonstration.

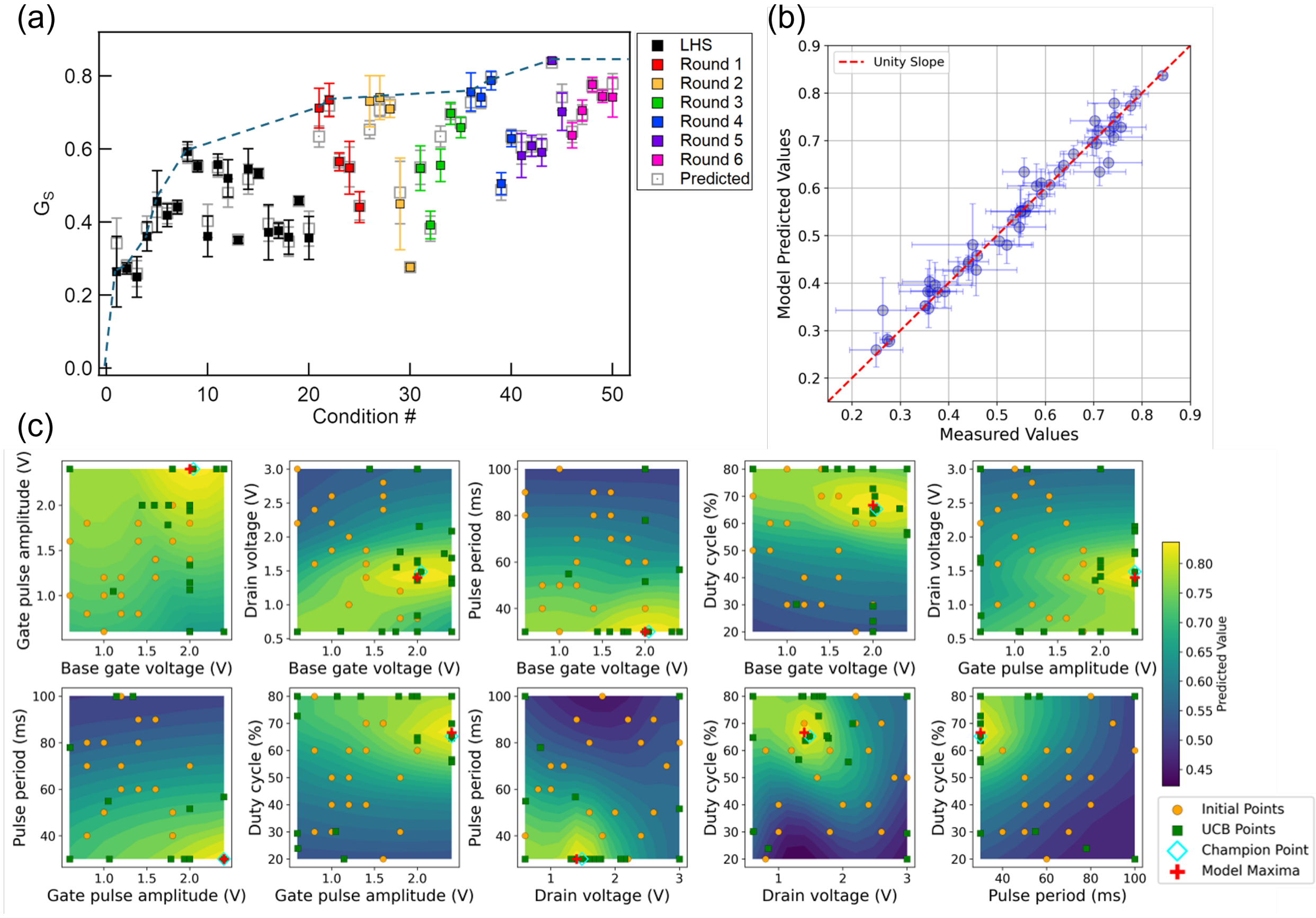

**Figure S3.** Experimental optimization of the source task (4-bits $G_S$). (a) Evolution of $G_S$ with BO test conditions. (b) Model accuracy of the final GPR trained on all 50 evaluations. (c) Heat maps of final GPR model predictions projected onto 2-D for each pair of input parameters.

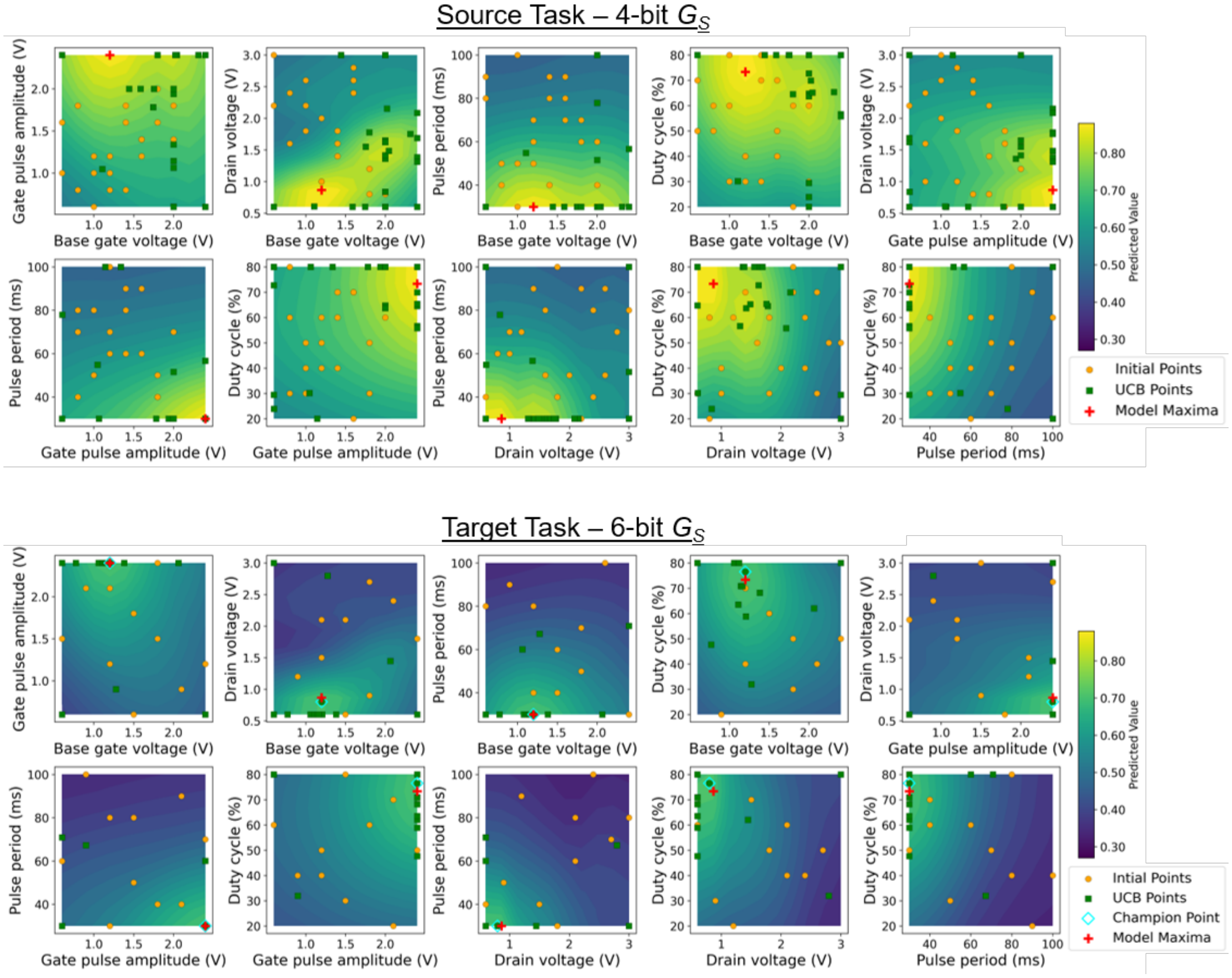

**Figure S4.** Heat maps of multi-task GP regression model predictions projected onto 2-D for each pair of input parameters for LHS initialization, showing both source and target tasks.

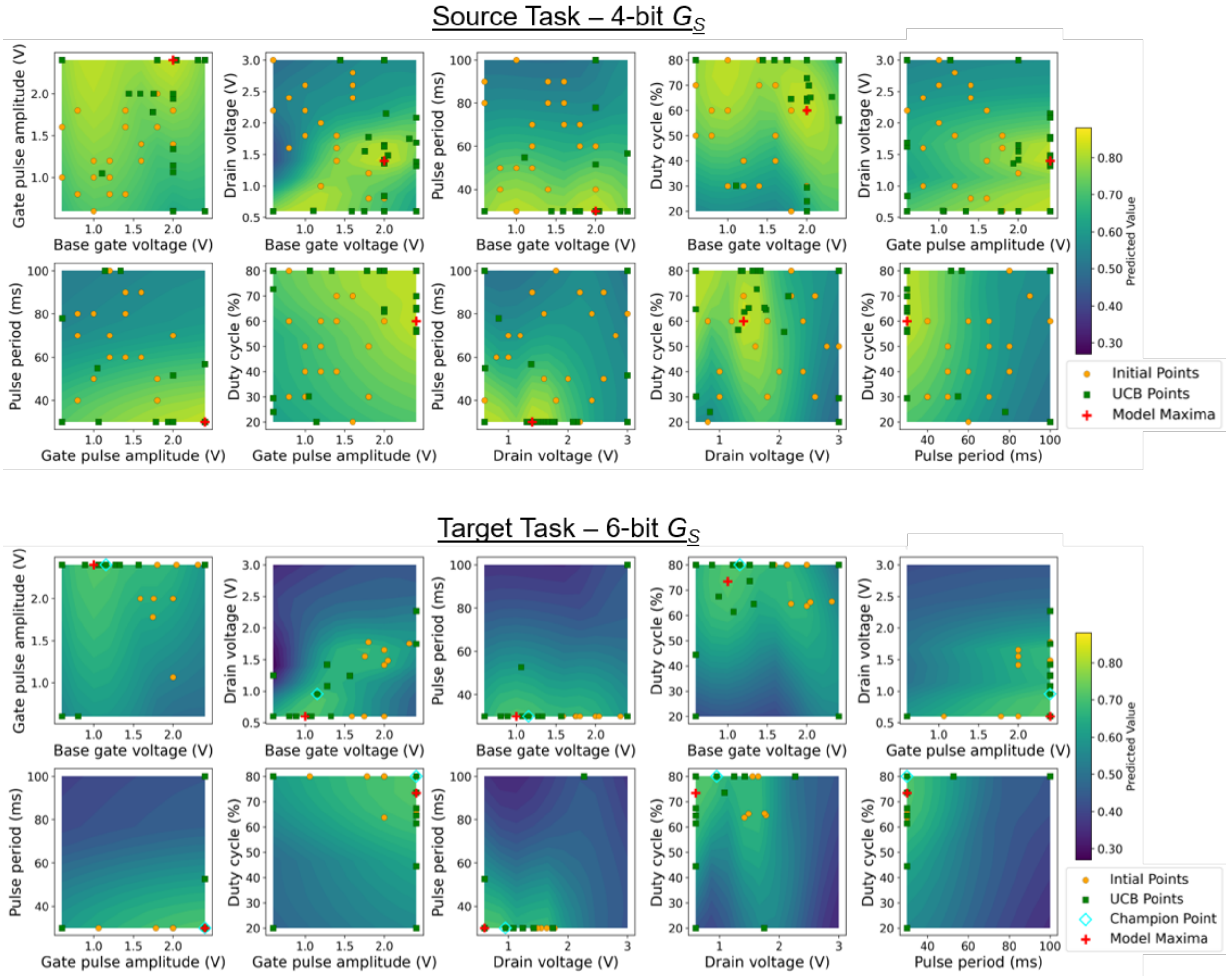

**Figure S5.** Heat maps of multi-task GP regression model predictions projected onto 2-D for each pair of input parameters for top-10 initialization, showing both source and target tasks.

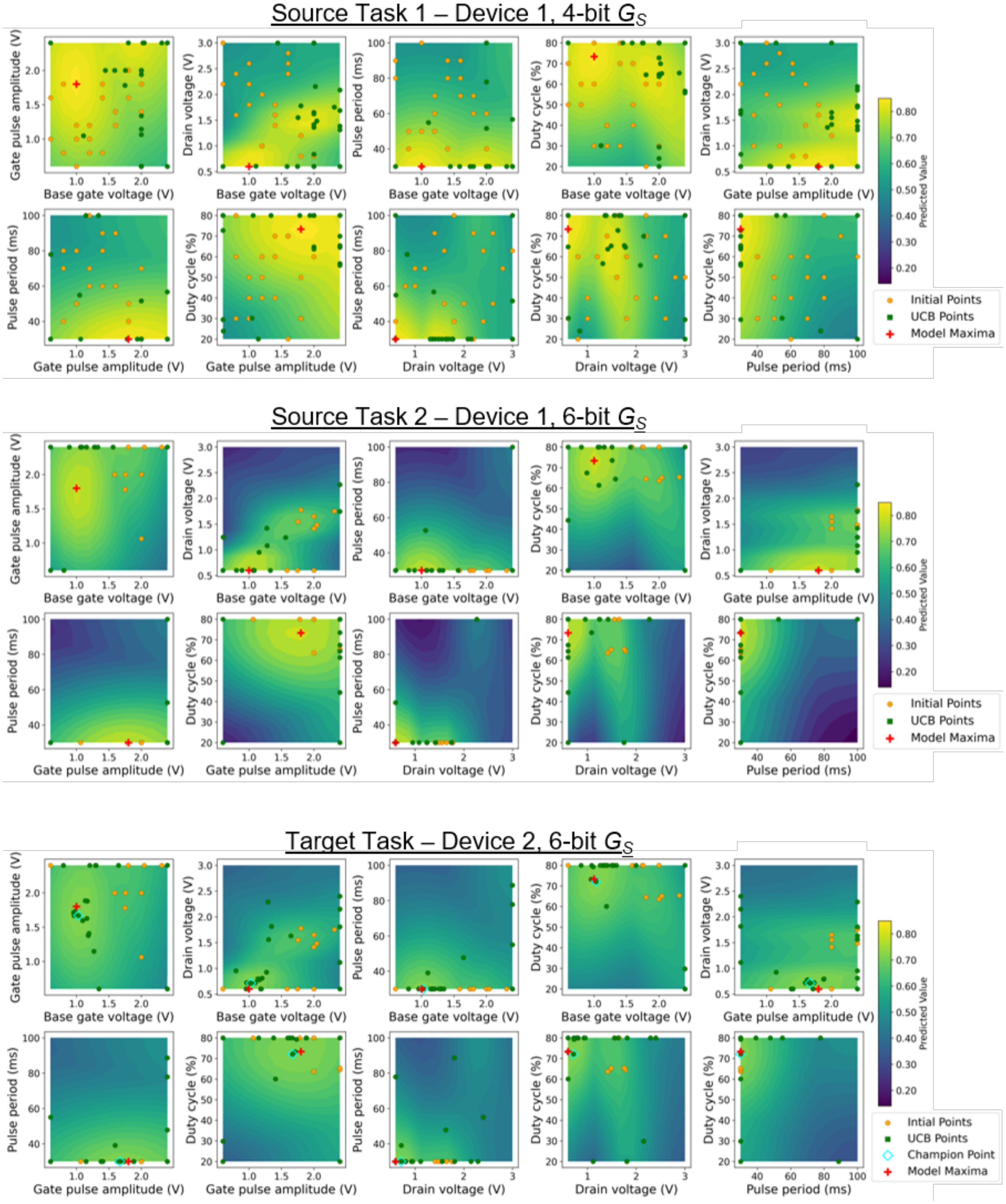

**Figure S6.** Heat maps of multi-task GP regression model predictions projected onto 2-D for each pair of input parameters for optimizing Device 2, showing both source tasks from both 4-bit and 6-bit measurements on Device 1 and the target task from Device 2.

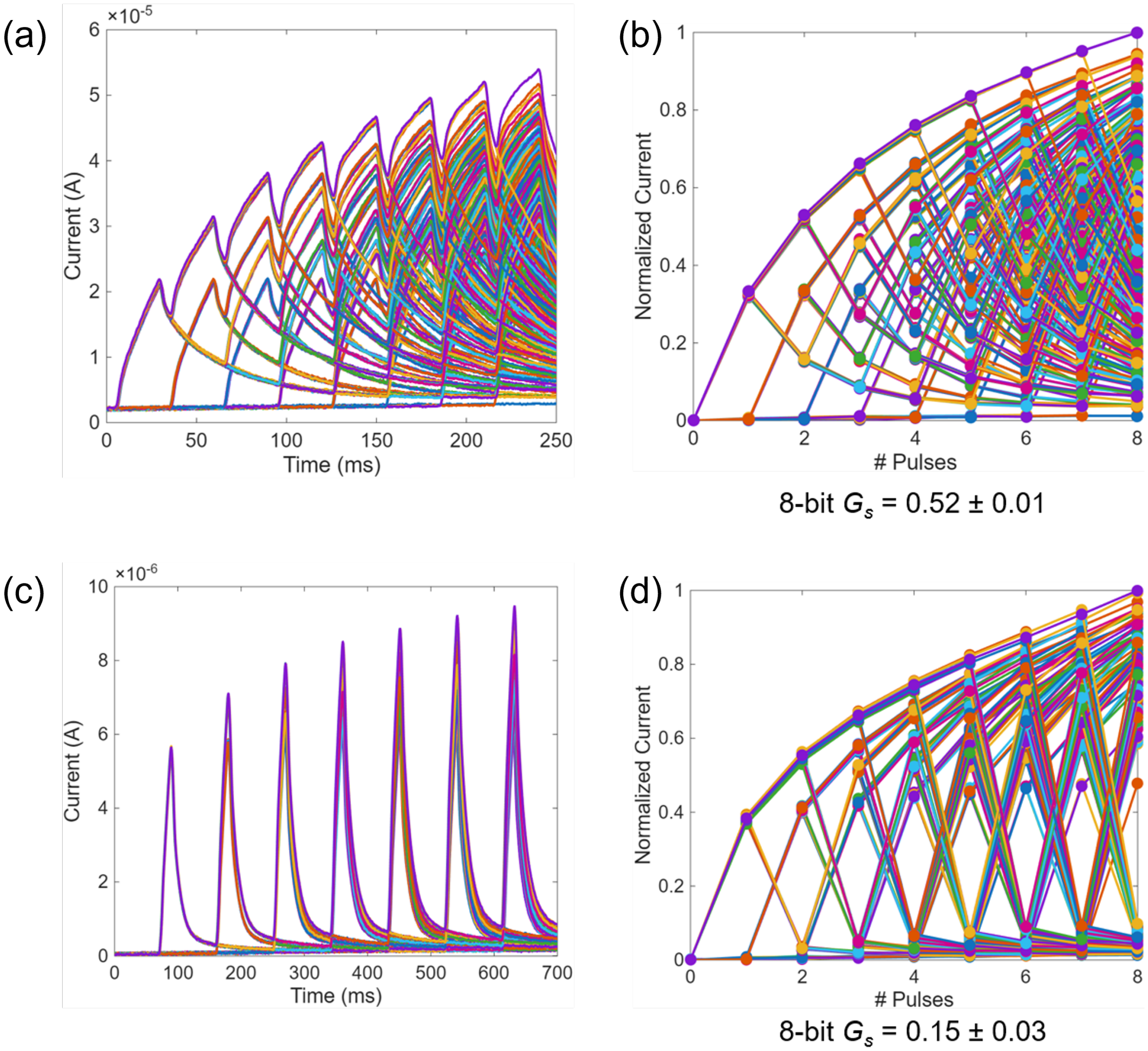

**Figure S7.** Output for 8-bits encoding using optimum 6-bit condition #53b (a-b) and a poor performing condition #55a (c-d). No optimization is performed for 8-bit measurements.

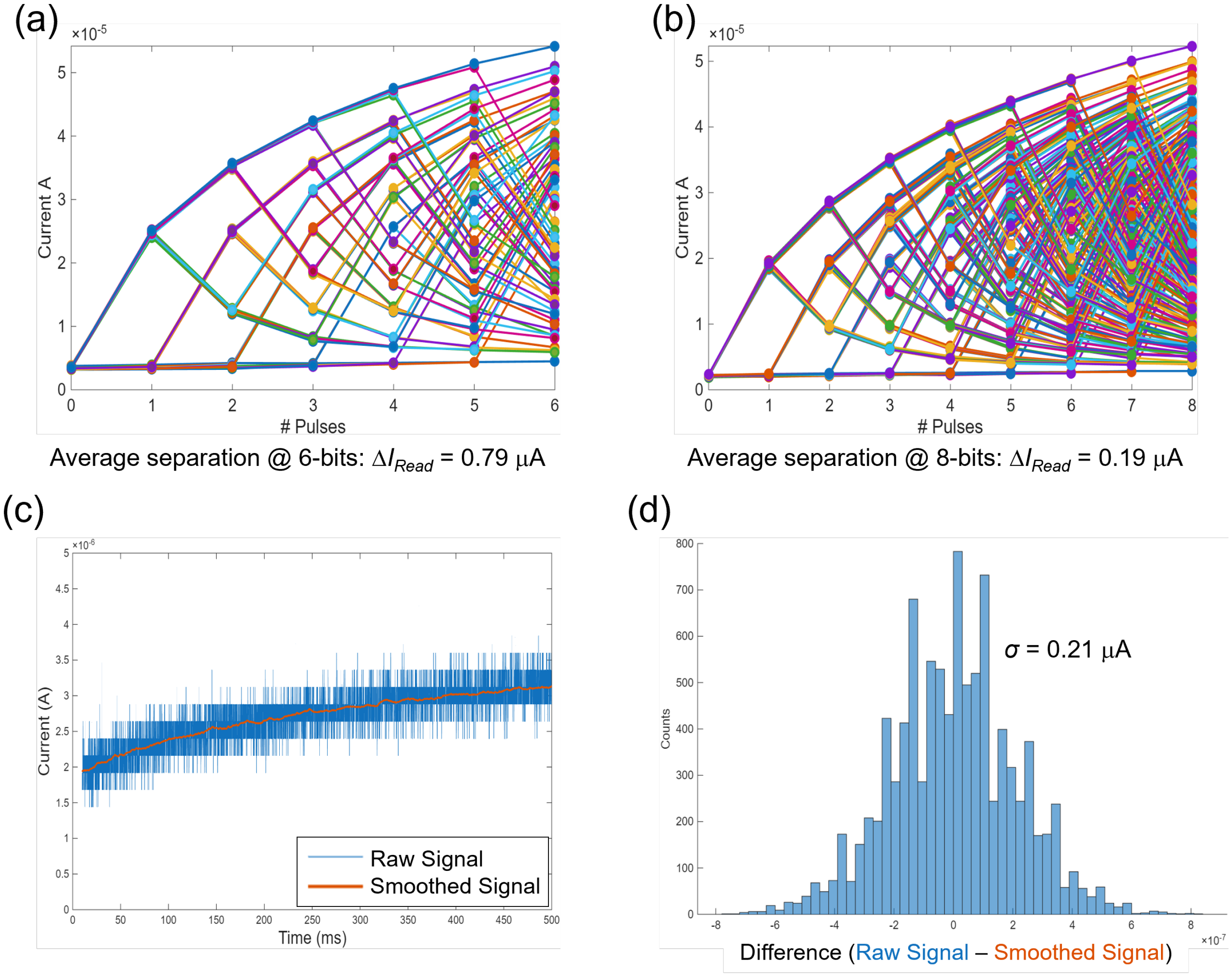

**Figure S8.** Measurement noise analysis of optimum condition #53b. (a) Outputs for 6-bits encoding, with final states separated by an average of 0.79 μA. (b) Outputs for 8-bits encoding, with final states separated by an average of 0.19 μA. (c) Raw signal for the 000000 pulse train, and smoothed version obtained by moving mean average. (d) Histogram of difference between raw and smoothed signal for 000000 pulse train, with a standard deviation of 0.21 μA and 95% confidence interval of 0.42 μA.

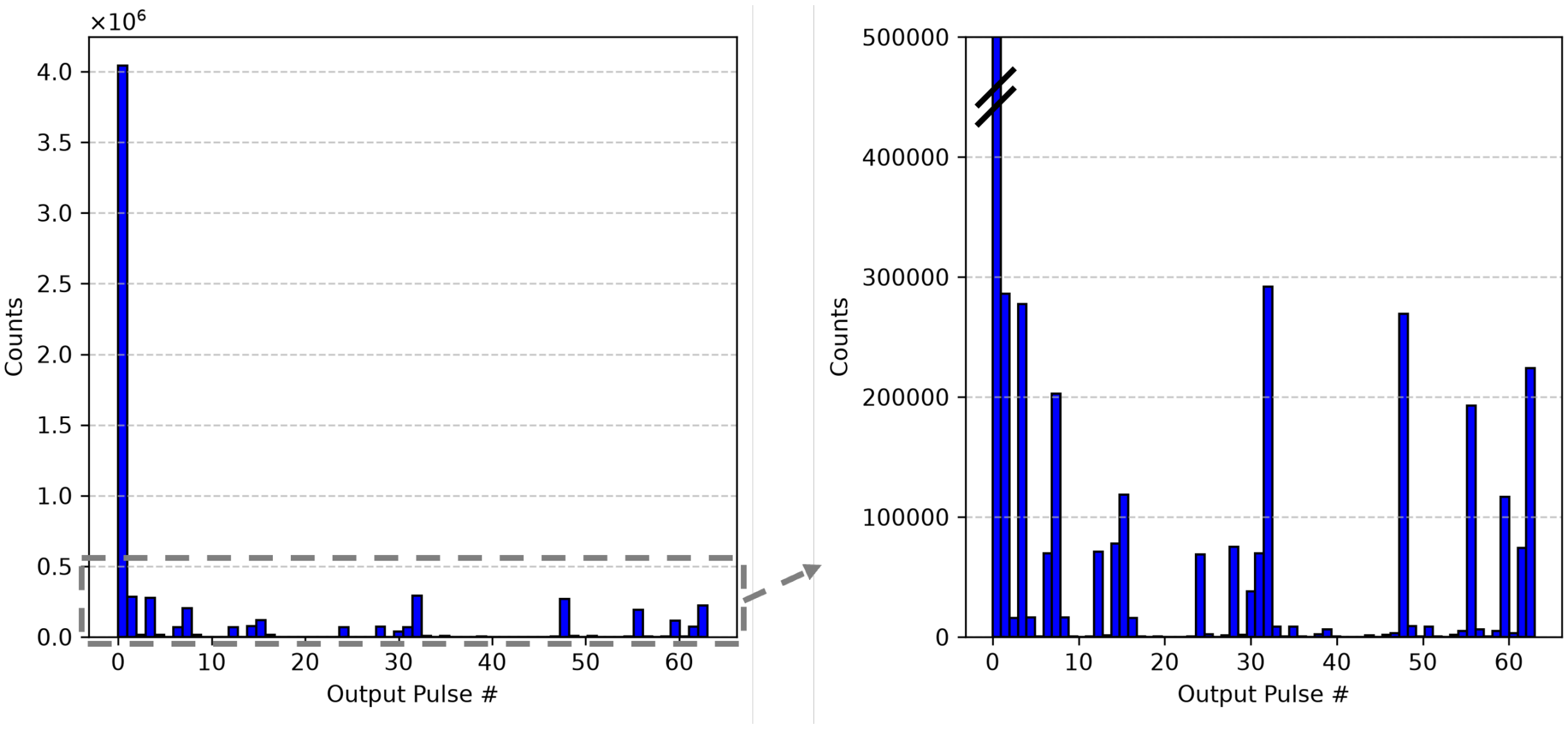

**Figure S9.** Distribution of 6-bit encoded pulse sequences from 0 (“000000”) to 63 (“111111”) for the entire 70,000 image MNIST digits dataset.

## Methods for Image Classification with EMNIST and KMNIST Datasets

For the EMNIST letters dataset [1] and KMNIST dataset [2], the full 28x28 pixel images are normalized and binarized before being converted into pulse streams. Each 784-pixel image is converted into 130 sequential binary pulse streams (the last 4 pixels being truncated), and the TFT output in fed through a $130 \times 64 \times 26$ ANN for EMNIST, with 26 outputs corresponding to class of letter, or $130 \times 64 \times 10$ ANN for KMNIST, with 10 corresponding hiragana output classes.

**Table S2.** Classification accuracies for 6-bit encoding with different datasets.

| | **MNIST Digits (0-9)** | | **EMNIST Letters (‘A’-’Z’)** | | **KMNIST Hiragana** | |
|---|---|---|---|---|---|---|
| | Training Set | Test Set | Training Set | Test Set | Training Set | Test Set |
| Con. 53b | 98.3% | 93.6% | 89.7% | 86.4% | 99.6% | 82.2% |
| Con. 55a | 94.6% | 88.9% | 87.5% | 84.4% | 97.8% | 79.6% |

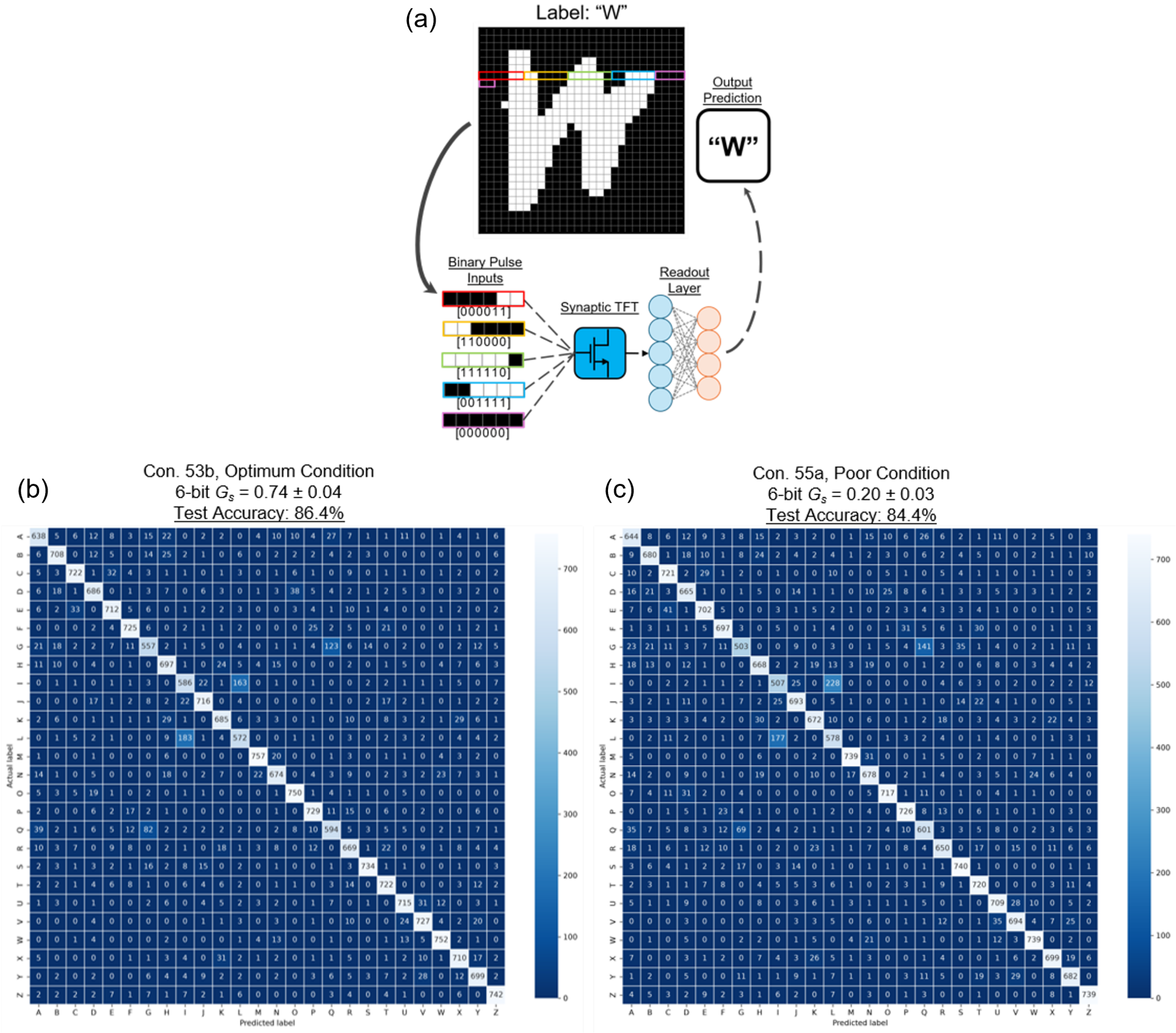

**Figure S10.** (a) Schematic of processing EMNIST handwritten characters for classification model training. Confusion matrices for classification models trained using the optimum condition #53b (b) and poor condition #55a (c).

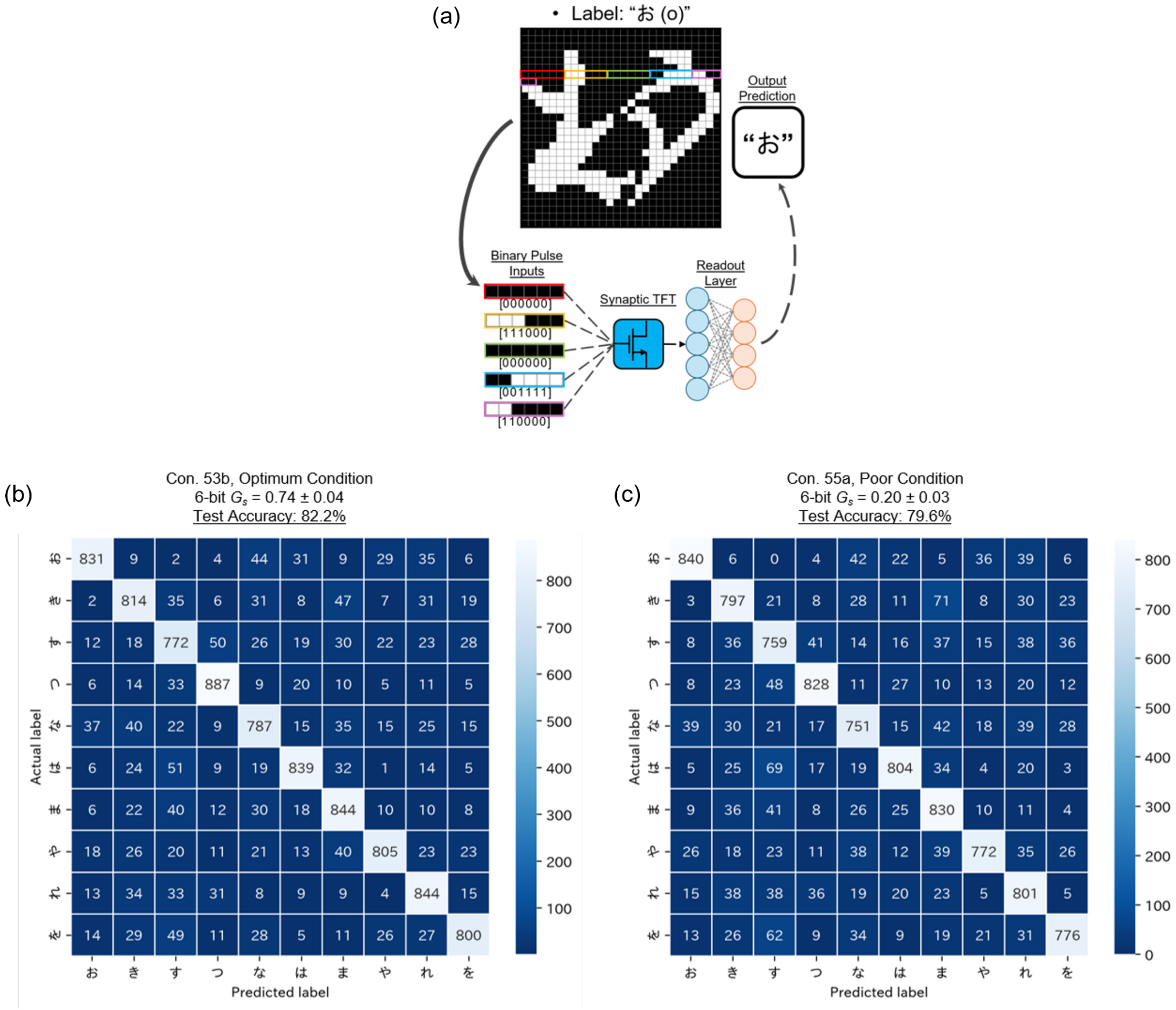

**Figure S11.** (a) Schematic of processing KMNIST hiragana for classification model training. Confusion matrices for classification models trained using the optimum condition #53b (b) and poor condition #55a (c).